\documentclass[11pt,a4paper]{article}

\newif\ifauthornotes
\authornotestrue

\usepackage[utf8]{inputenc}
\usepackage[T1]{fontenc}
\usepackage[english]{babel}
\usepackage{lmodern}
\usepackage[nopatch=footnote]{microtype}
\usepackage[margin=25mm]{geometry}
\usepackage{amsmath,amssymb,bm,mathtools}
\usepackage{graphicx,booktabs,array}
\usepackage[font=small,labelfont=bf,labelsep=period]{caption}
\usepackage{xcolor}
\usepackage[super,sort&compress]{natbib}
\setcitestyle{super,comma}
\usepackage[hidelinks,breaklinks]{hyperref}
\usepackage{url}
\usepackage{setspace}
\usepackage{needspace}
\usepackage{authblk}
\usepackage{comment}
\usepackage{cleveref}
\usepackage{authblk}
\usepackage{svg}

\addto\captionsenglish{}

\definecolor{editorblue}{RGB}{40,75,115}

\newcommand{\vct}[1]{\bm{#1}}
\newcommand{\mat}[1]{\bm{#1}}
\newcommand{\E}{\mathbb{E}}

\DeclareMathOperator{\tr}{tr}

\DeclareMathOperator*{\argmin}{arg\,min}
\newcommand{\norm}[1]{\left\lVert#1\right\rVert_2}

\IfFileExists{fig1.png}{}{%
  \IfFileExists{project_sources/05-fig1.png}{}{%
    \IfFileExists{../project_sources/05-fig1.png}{}{}}}

\newcommand{\optionalfigure}[3]{%
  \IfFileExists{#1}{\includegraphics[width=\linewidth]{#1}}{%
    \fbox{\parbox[c][#2][c]{0.94\linewidth}{\centering #3}}}}

\title{Adaptation by design in piezoelectric architected materials}
\author[1,$\dagger$]{Rodolfo Subert}
\author[1,$\dagger$]{Marco Benedetti}
\author[1,$\dagger$,*]{Marco Maurizi}

\affil[1]{The Italian Institute of Artificial Intelligence (AI4I), Turin, Italy}
\affil[$\dagger$]{All authors contributed equally}
\affil[*]{Corresponding author: \texttt{marco.maurizi@ai4i.it}}
\date{}

\begin{document}
\maketitle

\textbf{
Living systems adapt to mechanical disturbances by adjusting muscle forces to maintain balance or secure a grip\cite{HoneycuttNichols2014,JohanssonWestling1987}. Such adaptation couples sensing to physical response to maintain function as the environment changes. Active architected materials can perform increasingly complex motions\cite{SunEtAl2023,CuiEtAl2022,wang2024,veenstra2025activesolids}, yet how to design them to maintain function under external loads remains an open challenge. Here we design load-bearing piezoelectric lattices for adaptation by optimizing their structure, sensing and actuation together in a closed loop. Within arbitrarily shaped envelopes, our physics-based framework designs prescribed sensing and actuation modes, from individual responses to combinations of bending, extension, compression, shear and twist, while respecting manufacturing constraints. The resulting architectures reinforce the structure along likely disturbance directions and expand the range of deformations available for corrective actuation. Together, these changes yield a 20-fold improvement in adaptation performance under anisotropic loading compared with materials designed for actuation alone and subsequently operated with feedback control. This difference demonstrates that feedback alone cannot overcome the physical limitations imposed by material architecture. We further show that the sensing layouts that reconstruct external forces most accurately do not necessarily give the best adaptation: electrical measurements must inform the corrective motions needed to restore the target function. Our work extends the design of architected materials from prescribed responses to adaptive behaviour, providing a route to robotic matter that incorporates sensing, actuation and control into the load-bearing body\cite{mcevoy2015,McEvoyCorrell2018,pfeifer2007,pfeifer2009}. More broadly, our findings could guide the design of materials that learn to maintain function under changing loads, by coupling the mechanical information they acquire to the corrective responses they can produce\cite{SternEtAl2021,ChenEtAl2026}.}

Piezoelectric architected materials can carry loads, sense deformation and generate motion within the same structure. Deformation produces open-circuit voltages through the direct piezoelectric effect\cite{CuiEtAl2019,YangEtAl2019,LiEtAl2022,CuiEtAl2022,YuEtAl2023,ShiEtAl2024,SharmaEtAl2025}, whereas applied potentials drive deformation through the converse effect\cite{Crawley1987}. This coupling has long been exploited in self-sensing piezoelectric control\cite{Dosch1992,Hagood1992} and offers a physical basis for integrating robotic functions into a load-bearing material\cite{mcevoy2015,McEvoyCorrell2018}. Yet the presence of sensing and actuation does not ensure that a material can recover its intended shape when an external force displaces it. Recovery requires both the information needed to identify a correction and the mechanical capacity to produce it.

Architecture determines this capacity. Changes to an elastic network can establish long-range mechanical couplings\cite{Rocks2017}, accommodate several functions within the same body\cite{RocksEtAl2019} and produce prescribed motions or nonlinear responses\cite{BonfantiEtAl2020,maurizi2025graphmetamat}. Physical learning provides another route, allowing materials to develop task-specific mechanical responses through training-induced changes in their mechanical properties\cite{Stern2020,LeeEtAl2022,du2026learning}. Maintaining the desired functionality under changing loads places a further demand on these capabilities. The structure determines how a load deforms the material, while the actuation modes and their available amplitudes determine whether that deformation can be corrected. A design that performs well for an unloaded actuation task might therefore still have little capacity for correction. This obstacle can be overcome by designing mechanical structure and control together\cite{Zhao2009,Allison2014}. For architected materials, the challenge is to distribute stiffness and electromechanical coupling so that the target remains attainable across the expected loading distributions.

Sensing must also be designed around the desired functionality. In a piezoelectric lattice, architecture and electrode placement determine which combinations of load-induced strains appear in the electrical readouts. When the number of sensing electrodes is smaller than the unknown perturbations, different external forces can produce indistinguishable signals, while requiring different corrective actions. Sensor selection for accurate reconstruction\cite{Joshi2009,Manohar2018} therefore addresses a different objective from selecting measurements for control\cite{Tzoumas2021}. An error in a force component that strongly displaces the target may compromise adaptation, whereas an equally large error in a stiffer component may have little effect. The consequences also depend on which deformations actuation can correct. Sensing accuracy must therefore be assessed through the displacement remaining after correction, linking electrode design to structural mechanics and actuation.

Here we design three-dimensional piezoelectric truss lattices by incorporating environmental loads and the resulting closed-loop corrections into the optimization of geometry and electrodes. Comparing these lattices with designs optimized for actuation alone, we show how resistance to likely disturbances and a broader range of corrective motions work together to preserve function. We further establish how partial electrical measurements affect adaptation by quantifying the contribution of unresolved load components to the deformation to be corrected. The material adapts to changing loads by adjusting actuation within a fixed architecture. Our results show how designing this architecture for both sensing and corrective motion enables feedback to preserve its function.

\subsection*{Architecture enables adaptation}

\begin{figure}[p]
\centering
\includegraphics[width=\textwidth, trim={0cm 1cm 0cm 0cm},clip]{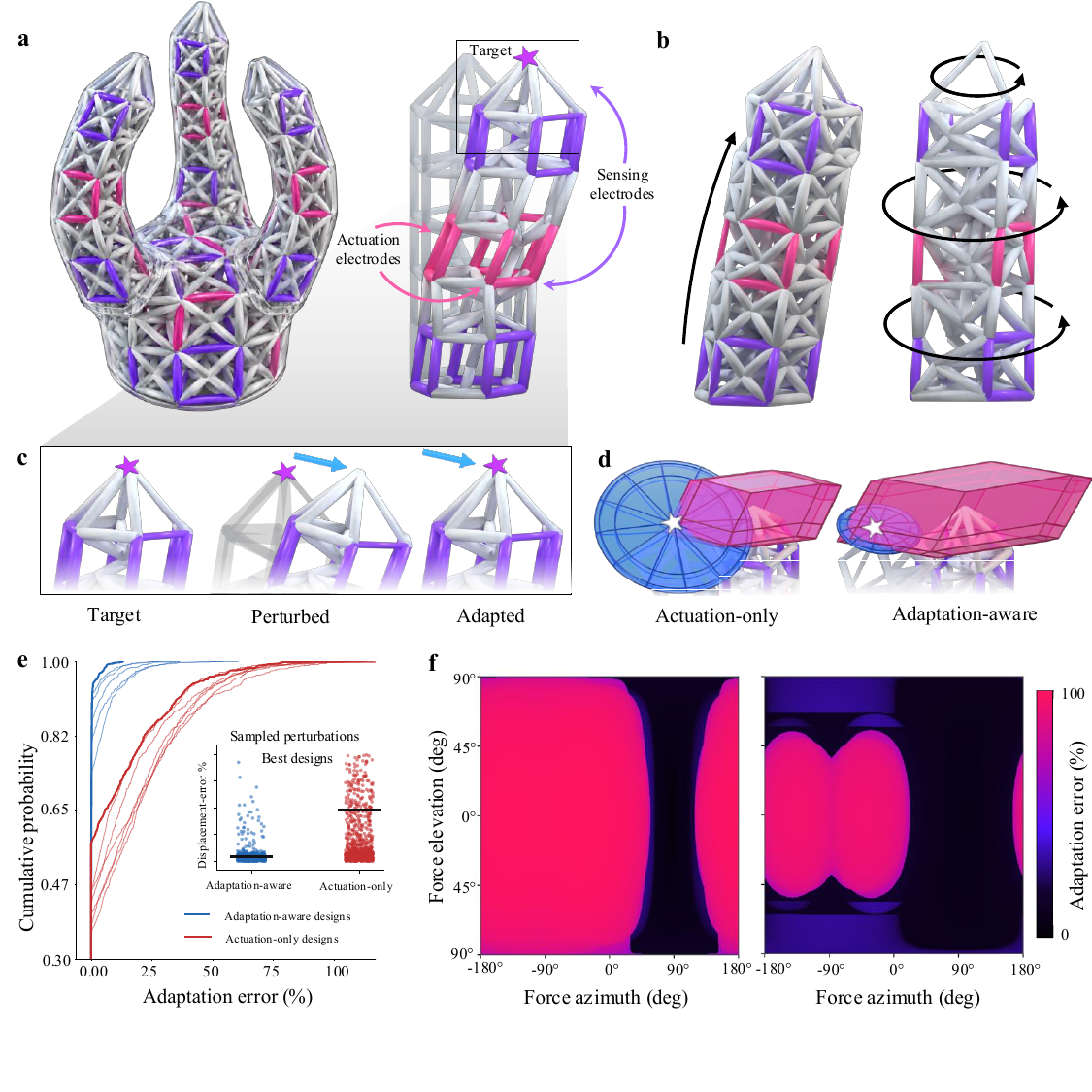}
\caption{\textbf{Architecture determines the corrections available for adaptation.} \textbf{(a)} Illustration of piezoelectric lattices arranged as a gripper, with an enlarged view of a single finger. Distributed actuation and open-circuit sensing electrodes are shown in pink and purple, respectively. \textbf{(b)} Collective actuation modes involving bend (left) and twist (right). \textbf{(c)} Target deformation (left), perturbation by an external load (center) and adaptation through electrical correction within the voltage bounds, while the load remains applied (right). Stars mark the target tip position and blue arrows indicate the load. Each image represents an equilibrium state. \textbf{(d)} Actuation polytope (magenta) and $0.99$ confidence required-correction ellipsoid (blue) for actuation-only (left) and adaptation-aware (right) designs, expressed in tip-displacement coordinates. The ellipsoid is the affine image of the selected confidence region in force space. Containment within the polytope means that every load in this region can be corrected within the voltage limits. \textbf{(e)} Cumulative distributions of relative adaptation error, $||\mathbf{u}-\mathbf{u}^{\ast}||/||\mathbf{u}^{\ast}||$, under Gaussian random loads. Each curve corresponds to a structure optimized for actuation alone (red) or adaptation (blue). Thick curves identify the best design in each class; the inset shows their sampled errors, with black horizontal bars indicating the means. \textbf{(f)} Relative adaptation error after bounded correction at fixed force magnitude at $0.99$ confidence, plotted against force azimuth and elevation for the actuation-only (left) and adaptation-aware (right) designs. Both maps share the same logarithmic colour scale. Adaptation-aware design reduces the region of force directions with large residual errors.}
\label{fig:adaptation}
\end{figure}

We design piezoelectric lattices for tasks specified by local displacements or collective deformations, including bending, extension, compression, twist and shear. Such lattice can, for example, actuate a micro-gripper (Fig.~\ref{fig:adaptation}a-b and Supplementary Information). A single architecture can also support several electrically selected actuation modes (Supplementary Information). To illustrate our design pipeline, we consider a lattice whose tip displacement $\vct u$ must achieve a prescribed value $\vct u^*$, as the tip is subject to changing external forces. Interconnected piezoelectric struts support the tip, distributed electrodes drive its motion, and open-circuit voltages provide information about the applied force. Starting from the nominally actuated state, an external load displaces the tip and the voltages are adjusted to restore the target (Fig.~\ref{fig:adaptation}c). Reaching the target without an external load does not guarantee that it can be recovered under loading. This task therefore tests whether the lattice can maintain its function while interacting with its environment.

We compare lattices optimized to reach the unloaded target (actuation-only) with lattices optimized to maintain it under forces drawn from a prescribed distribution (adaptation-aware). Both are designed using a fully differentiable finite-element model of the coupled mechanical and electrical response (Methods). Gradients through this coupled solution guide changes to strut radii and internal node positions, subject to manufacturing constraints. We first take the applied force to be known exactly, so that sensing errors do not obscure the contribution of architecture. For each load, both designs are allowed the best correction permitted by the voltage bounds. This establishes their maximum adaptation performance under ideal sensing (Methods); incomplete measurements are considered in the next section.

The physical limit on adaptation becomes clear when the available actuation displacements are compared with those required under load. The allowed voltages generate a bounded set of tip displacements, represented by the actuation polytope\cite{Girard2005} in Fig.~\ref{fig:adaptation}d. To recover the target, actuation must supply the difference between the target displacement and the displacement induced by the external force. Full correction is possible when this required actuation displacement lies within the polytope (Methods). For Gaussian forces, a confidence ellipsoid in force space maps to an ellipsoid of tip actuation displacements (Fig.~\ref{fig:adaptation}d; Methods). The two design strategies change this geometry in different ways. Both extend the actuation polytope to include the unloaded target (comparison with the initial design is shown in Supplementary Information). Adaptation-aware design, crucially, also reduces compliance along the directions where large external forces are more likely, reducing the corrections required in those directions. Changes to the reachable set and to the load-induced deformation thus work together to increase the fraction of disturbances that can be corrected: actuation-only design makes the unloaded target reachable but leaves much of the correction ellipsoid associated with force probability $0.99$ outside the actuation polytope; while in the adaptation-aware example, increased stiffness against disturbances brings the ellipsoid largely within the reachable set, substantially increasing the probability of exact target recovery (Supplementary Information).

These differences are reflected in the distribution of relative adaptation errors $||\vct u- \vct {u^*}||/||\vct {u^*}||$, when the tip is subject to random forces sampled from a Gaussian distribution (Fig.~\ref{fig:adaptation}e). Across the several optimization runs, adaptation-aware lattices have lower mean errors and a higher probability of restoring the target. The inset compares the relative adaptation error for the two best designs. Under the same voltage bounds, the adaptation-aware lattice achieves an approximately 20-fold reduction in mean adaptation error. Resolving the error by force direction shows where the improvement occurs (Fig.~\ref{fig:adaptation}f). Actuation-only designs leave broad ranges of loading directions for which the target cannot be restored. Including the load distribution during design narrows these ranges and extends the directions over which actuation can recover the target. This geometry gives a physical interpretation of structural design for control\cite{Zhao2009}. Stiffness limits the displacement caused by a load, while electromechanical coupling supplies the motion needed to correct it. Adaptation-aware design brings these two effects into the same objective, reinforcing the structure against disturbances while retaining the motions required to preserve function (tip displacement in this case).

\subsection*{Mechanics determines sensing requirements}
\begin{figure}[!ht]
\centering
\includegraphics[width=0.99\textwidth, trim={1.5cm 3cm 1.5cm 0},clip]{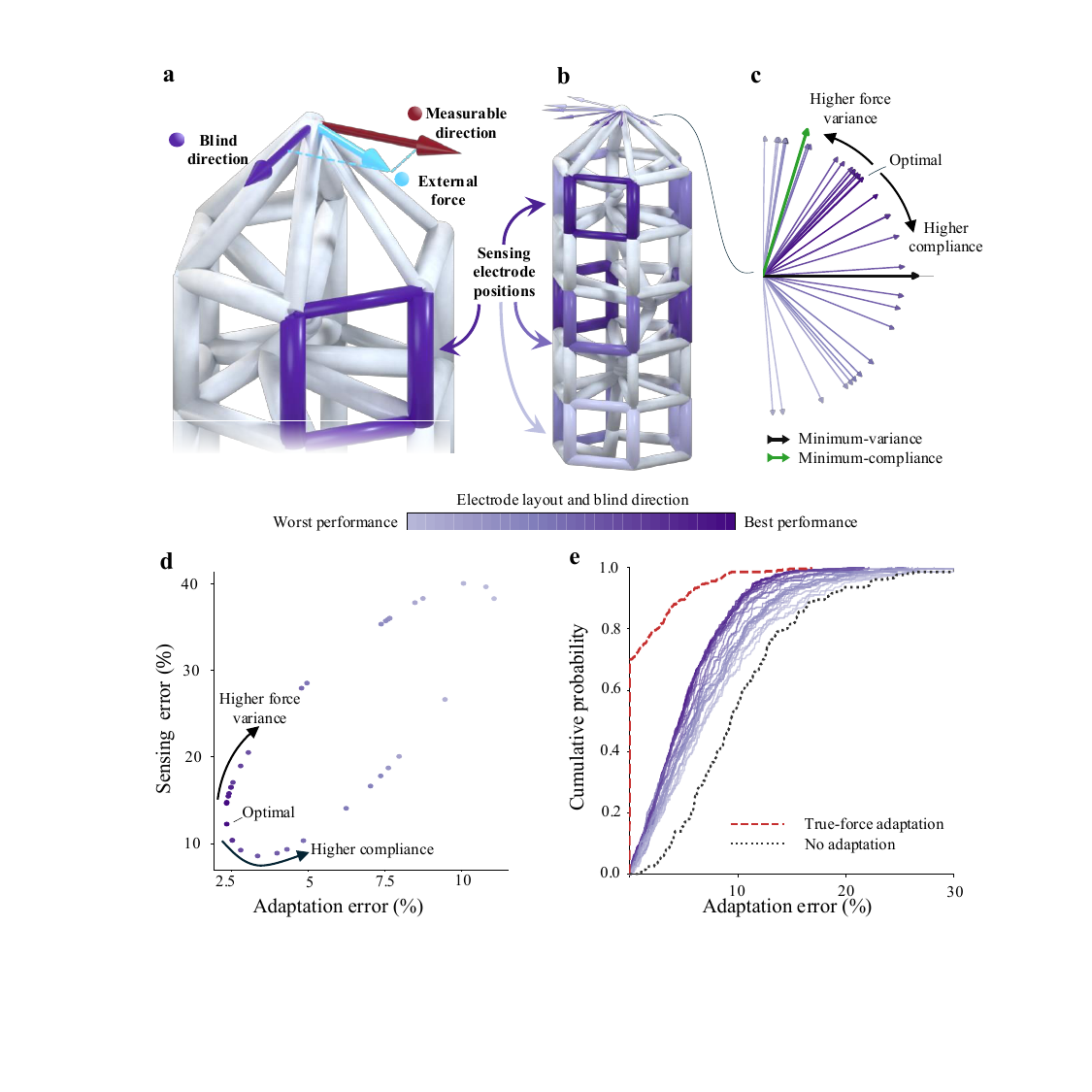}
\caption{\textbf{Mechanics determines the information needed for adaptation.}
\textbf{(a)} One sensing electrode (violet struts) is applied to the structure. When a two-dimensional force (light blue arrow) is inferred through a single sensing electrode, a blind direction appears (violet arrow). Forces that differ only along a blind direction result in the same measured voltage: only the components of the applied load orthogonal to the blind directions can be measured exactly, the remaining components must be inferred leveraging prior knowledge on the force distribution.
\textbf{(b)} One sensing electrode placed in different locations, coloured from lowest to highest resulting mean adaptation error. The corresponding blind directions are shown in the same colours.
\textbf{(c)} Blind direction of each sensing layout,  in the same colour-coding. Black arrow: minimum-variance direction of the force distribution. Green arrow: minimum compliance direction of the design. Good adaptation performance reflects a trade-off between force reconstruction fidelity and minimization of the mechanical effect of an imperfectly reconstructed force.
\textbf{(d)} Scatter plot of mean relative force reconstruction error (i.e., sensing error) $||\vct f-\vct{\hat f}||/||\vct{\hat f}||$ vs. relative adaptation error $||\vct u-\vct{u^*}||/||\vct{u^*}||$, for different electrode layouts, in the same colour-coding.
\textbf{(e)} Relative displacement-error distributions for the different layouts with two reference limits: correction using the true force (red dashed line), which gives the best performance available to the structure; and the lower performance bound corresponding to nominal actuation without any adjustment for the external load (black dotted line).
}
\label{fig:sensing}
\end{figure}

The preceding results assume that the external force is known exactly. With fewer independent sensing readouts than unknown force components, the linear electrical response necessarily leaves some force directions unobserved. Loads that differ along these \textit{blind directions} produce the same signal, yet may require different corrective voltages. The measured signal and prior knowledge of the force distribution provide an estimate $\hat{\vct f}$, but leave uncertainty in the unresolved components (Methods). Fig. ~\ref{fig:sensing}a-b illustrates this ambiguity for a lattice with one sensing electrode subjected to a random horizontal force $\vct f$. Each electrode position is shown in the same colour as its blind direction, which depends on both the sensing layout and the lattice geometry. Limited sensing is a practical concern: electrode placement is delicate and time-consuming, while environmental interactions can introduce several independent force components. The question is therefore which force direction can remain unobserved with the least consequence for the task.

Comparing electrode layouts on the same lattice shows that better force reconstruction does not necessarily produce better adaptation. For reconstruction alone, the preferred blind direction is the least variable principal component of the force distribution, which minimizes the unresolved force variance (Methods). The mechanical consequences of that uncertainty, however, depend on direction. A small error in an estimated force can produce a large displacement if it acts along a compliant direction, whereas a larger error may be tolerated along a stiff direction. The best sensing layout must therefore account for both the uncertainty in the force and the adaptation error it produces after correction (Methods). Fig.~\ref{fig:sensing}c makes this competition explicit. The black arrow marks the direction of least-variable principal component for the force distribution, and the green arrow marks the direction of minimum compliance. Coloured arrows show the blind directions of the electrode layouts, with colours ordered by their adaptation error norm. The layouts that best preserve the target align with neither limiting direction. As seen in Fig.~\ref{fig:sensing}d, moving the blind direction towards the minimum-variance direction improves force reconstruction, but leaves the remaining uncertainty along a more compliant direction. Moving it towards the minimum-compliance direction reduces the mechanical sensitivity to unresolved forces, but the increase in force uncertainty outweighs this benefit. The optimum lies between these two choices, where their combined effect on the corrected displacement is smallest.

The choice of electrode determines how much of the lattice's capacity for adaptation can be used (Fig.~\ref{fig:sensing}e). We compare the relative adaptation error distributions for the different layouts with two reference limits: correction using the true force (red dashed line), which gives the best performance available to the structure; and the lower performance bound corresponding to nominal actuation without any adjustment for the external load (black dotted line). At large error thresholds, the separation between optimized and suboptimal electrode layouts is comparable to that between perfect sensing and no adaptation. Thus, even when the architecture can supply a correction, the electrode layout can substantially limit its use. Sensing for adaptation must resolve forces according to their consequences for the target, with the load statistics and mechanical response together determining which uncertainties can be tolerated.

\subsection*{Discussion}
Two physical limits emerge from these results. Even with exact force information, adaptation requires the available actuation to supply the correction demanded by the load. With incomplete measurements, it also depends on how differently the material responds to forces that produce the same electrical signal. Architecture governs both limits: it determines the deformation caused by a disturbance and the consequences of uncertainty in that disturbance. Accounting for these together makes the function maintained under load part of the design objective, alongside the motion produced by actuation.

Tip displacement is only one way to define the functionality to be maintained. The same design problem can be posed for collective deformation measures derived from Cosserat kinematics\cite{cosserat1909theorie}, and our analysis carries over directly whenever functionality can be defined in terms of linear functions of the design's mechanical and electrical degrees of freedom (Supplementary Information). Nonlinear tasks would require corresponding extensions of these analyses. Also, our design pipeline allows the optimization of a single design for multiple functionalities, selected by different voltage commands (Supplementary Information). 

The predicted proprioceptive adaptive loop combines micrometric displacements with sub-nanonewton force resolution, suggesting a route to the experimental realization of intelligent micromechanical devices. These could support integrated actuation and sensing in atomic force microscopy~\cite{ruppert2013selfsensing,giessibl2000quartz}, positioning of magnetic probes in high-force magnetic tweezers~\cite{kollmannsberger2007magnetic}, and gentle mechanical characterisation of soft biological materials~\cite{radmacher1994elasticity}, including single-cell manipulation with force sensing~\cite{kim2008microgripper,xu2024picosprings,gonzalez2016rupture}.

This approach builds on proprioceptive piezoelectric metamaterials\cite{CuiEtAl2022}, the joint design of structure and control\cite{Zhao2009,Allison2014}, and sensing chosen for a control task\cite{Tzoumas2021}. Here, stiffness, voltage-limited actuation and electrical readouts are designed together to preserve functionality under unknown environmental loads. The approach also complements physical learning of mechanical responses\cite{LeeEtAl2022,du2026learning}. The architecture is established before operation for a specified force distribution; the material subsequently adapts through changes in voltage while retaining that architecture. The present results are computational and concern quasistatic, linear piezoelectric response under specified force statistics. Dynamic stability remains to be established, together with the effects of dielectric and mechanical nonlinearities, readout noise and fabrication variability. The benefits of designing structure, sensing and actuation together are not limited to a Gaussian force distribution, but persist across a broad range of load distributions (Supplementary Information). Within this scope, our results provide a mechanical basis to embodied intelligence\cite{pfeifer2007,pfeifer2009,mcevoy2015}. Resistance to disturbances reduces the corrective motion required, while a weak mechanical response to unresolved forces reduces the information needed for correction. Architecture can therefore shape both how a material responds to sensory signals and how much it needs to sense to preserve its function.

\clearpage

\bibliographystyle{unsrtnat}
\bibliography{adaptation_by_design}
\clearpage
\section*{Methods}

\subsection*{Electromechanical model}

We represent the lattice with a linear piezoelectric finite-element model under small displacements and quasistatic loading. Each beam is modelled as a three-dimensional Timoshenko piezoelectric beam with axial piezoelectric coupling\cite{PoyaEtAl2015}. The piezoelectric properties of the structure depend on its geometry, and are computed by simulating a poling procedure. 
The FE electrical DOFs are partitioned into free $\vct\Phi_f$, actuation $\vct\Phi_a$, and sensing DOFs $\vct\Phi_e$. The actuation and sensing DOFs are further partitioned into electrode patches, i.e. sets of FE nodes that share the same potential. This corresponds to implementing equipotential boundary conditions across the patches. For sensing electrodes, the total charge on an electrode is assumed to be zero (ideal open-circuit patch), and the shared potential is a free variable, to be determined by the solution of the FE system. For actuation electrodes, the shared potential is imposed as a boundary condition, and the corresponding reaction charge can be determined from the solution of the FE system.

After prescribed degrees of freedom have been eliminated and electrode patch constraints enforced, the electromechanical unknowns $\vct z=(\vct u,\vct\Phi_f,\vct\Phi_e)$ satisfy
\begin{equation}
 \mat K_r\vct z=\vct b_0+\mat B_f\vct f+\mat B_\Phi\vct\Phi_a,
 \label{eq:reduced-fe}
\end{equation}
where $\mat K_r$ is the stiffness matrix of the system, $\vct f\in\mathbb R^d$ represents the environmental loads and the offset $\vct b_0$ results from the mechanical Dirichlet boundary conditions, and determines the DOFs in the absence of external forces, when $\vct\Phi_a=\vct 0$. Solving \cref{eq:reduced-fe} ($\mat K_r$ is invertible) and projecting onto the mechanical and electrical DOFs respectively one obtains
\begin{align}
 \vct u&=\vct u_0+\mat C\vct f+\mat A\vct\Phi_a,\label{eq:affine}\\
 \vct \Phi_e&=\vct \Phi_{e,0}+\mat D\vct\Phi_a+\mat H\vct f,
 \label{eq:readout}
\end{align}
where $\mat C$ is the force-to-displacement and $\mat H$ maps forces to readouts. Matrices $\mat A$, $\mat C$, $\mat D$ and $\mat H$ are trivially related to $\mat K_r$. The quantity $\vct d:=\vct \Phi_e-(\vct \Phi_{e,0}+\mat D\vct\Phi_a)=\mat H\vct f$ represents the readout signal due to the environmental force, and will be used for sensing. 

\subsection*{Bounded actuation policy}
The actuation policy must select the actuation voltages most conducive to the desired functionality of the design. In this presentation, we assume that such functionality can be described in terms of a linear function of the degrees of freedom of the design $\vct y=\mat S\vct u$, for which a target value $\vct y^\star$ is provided. Matching a specific mechanical deformation, or a specific reaction force to the environment, or a specific voltage profile across the structure, fall into this category. The extension to non-linear functions of the degrees of freedom is straightforward. Actuation voltages are bounded by manufacturing and operating limits of the design. The condition $\vct\Phi_{\min}\leq\vct\Phi_a\leq\vct\Phi_{\max}$ defines the admissible box $\mathcal V$. The displacement set that can be generated by bounded voltages in the absence of external forces is then a zonotope\cite{Girard2005}
\begin{equation}
 \mathcal P_V=\{\vct u_0+\mat A\vct\Phi:\vct\Phi\in\mathcal V\}.
 \label{eq:polytope}
\end{equation}

Assuming a known force value $\vct f$, the control policy selects the actuation potential driving the deformation as close as possible to the target: 
\begin{equation}
 \vct\Phi^\star(\vct f)\in\argmin_{\vct\Phi\in\mathcal V}
 \norm{\mat S(\vct u_0+\mat C\vct f+\mat A\vct\Phi)-\vct y^\star}^{2}
\label{eq:controller}
\end{equation}
i.e. a convex quadratic problem. On a given architecture, this complete-information correction provides a lower bound on the error attainable by tuning the potential to approximately reconstructed environmental forces.

\subsection*{Force inference under partial observation}
In general, the designs will operate in contact with an environment, modelled in terms of a prior distribution on the applied forces $P(\vct f)$. The force applied at any time is unknown, and must be reconstructed from the readings of the sensing electrodes. From the knowledge of the boundary conditions, the actuation potentials and the measured electrode potentials, the quantity $\vct d:=\vct \Phi_e-(\vct \Phi_{e,0}+\mat D\vct\Phi_a)$ can be computed. Since $\vct d=\mat H\vct f$, inferring the force amounts to a problem of inference under linear observations. The blind subspace $\mathcal N_H:=\ker\mathbf H$ contain forces that leave no explicit trace in the sensing potentials, and the components of the force in that subspace are inferred from the conditional mean $\widehat{\vct f}=\E[\vct f\mid\vct d]$, minimizing the expected squared error in force reconstruction\cite{Kay1993}. For a Gaussian prior $\mathbf f\sim\mathcal N(\boldsymbol\mu,\boldsymbol\Sigma_f)$ the conditional mean and covariance are well known\cite{Marsaglia1964}:
\begin{align}
 \widehat{\vct f}
 &=\vct\mu+\mat\Sigma_f\mat H^{\mathsf T}
 (\mat H\mat\Sigma_f\mat H^{\mathsf T})^+
 (\vct d-\mat H\vct\mu),\label{eq:posterior-mean}\\
 \mat\Gamma
 &=\mat\Sigma_f-\mat\Sigma_f\mat H^{\mathsf T}
 (\mat H\mat\Sigma_f\mat H^{\mathsf T})^+
 \mat H\mat\Sigma_f,
 \label{eq:posterior-covariance}
\end{align}
where the superscript $+$ denotes the Moore--Penrose pseudoinverse. In singular cases, conditioning is restricted to supported observations. Exact force recovery requires $\mat H$ to have full column rank on the supported disturbance subspace; although the number of electrodes alone does not establish this condition, as pathological ''uninformative" electrodes can exist, in our numerical analysis we find that $\text{Rank}(\mat H)=n_e$. 

\subsection*{Actuation under inferred force}
Denoting by $\widehat{\vct f}(\vct f)$ the force inferred from the electrical readouts, and by $\vct\Phi^\star(\widehat{\vct f})$ the actuation potentials selected to compensate for the inferred force,
\begin{equation}
 \vct\Phi^\star(\widehat{\vct f})\in\argmin_{\vct\Phi\in\mathcal V}
 \norm{\mat S(\vct u_0+\mat C\widehat{\vct f}+\mat A\vct\Phi)-\vct y^\star}^{2}
 \label{eq:controller2}
\end{equation}
the adaptation error factors neatly into two contributions:
\begin{equation}
    \vct y-\vct y^\star = \underbrace{\mat S(\vct u_0+\mat C\widehat{\vct f}+\mat A\vct\Phi^\star(\widehat{\vct f}))-\vct y^\star}_{\text{residual for the inferred force}}
    +\underbrace{\mat S\mat C(\vct f-\widehat{\vct f})}_{\text{mechanical effect of sensing error}}.
    \label{eq:displacement_error_decomposition}
\end{equation}
The first contribution $\vct r(\widehat{\vct f})$ comes from the limited actuation capabilities of a design that might not be able to adapt to the environment even with perfect knowledge of the interaction. The second contribution reflects the additional drop in performance caused by sensing errors, and vanishes if $\widehat{\vct f}=\vct f$. The good performance of the design rests on making both actuation and sensing errors as small as possible: the compliance matrix $\mat C$ and the actuation matrix $\mat A$ shape the responses to loads and voltage components, while the sensing electrode positioning impacts the quality of force reconstruction. The resulting mean-square adaptation error reads (the cross term vanishes because the conditional-mean estimation error has zero conditional expectation)
\begin{equation}
 \E\norm{\vct y-\vct y^\star}^{2}
 =\E\norm{\vct r(\widehat{\vct f})}^{2}
 +\underbrace{\tr[(\mat S\mat C)\mat\Gamma(\mat S\mat C)^{\mathsf T}]}_{J_{\mathrm{blind}}},
 \label{eq:task-risk}
\end{equation}
where $\mat\Gamma$ is the conditional covariance of \cref{eq:posterior-covariance}. If the correction for the inferred force is reachable for every relevant observation, $\E\norm{\vct r(\widehat{\vct f})}^{2}=0$ and $\E\norm{\vct y-\vct y^\star}^{2}=J_{\mathrm{blind}}$ depends solely on the interplay between blind directions and mechanical stiffness of the design. Otherwise, the first term in equation~\eqref{eq:task-risk} remains, and layouts must be ranked by the full error $\E\norm{\vct y-\vct y^\star}^{2}$. 
 
\subsection*{Design optimization: geometry and sensing layout}
The design variables are the strut radii and internal rest-node positions, subject to manufacturing constraints. For adaptation-aware design, the objective is the sample mean of the displacement-error norm after bounded correction with complete force information,
\begin{equation}
 \mathcal L_{\mathrm{design}}(\vct\theta)
 =\frac{1}{N}\sum_{i=1}^{N}
 \norm{\mat S (\vct u_0(\vct\theta)+\mat C(\vct\theta)\vct f_i
 +\mat A(\vct\theta)\vct\Phi^\star(\vct f_i;\vct\theta))-\vct y^\star},
 \label{eq:design-loss}
\end{equation}
where $\vct\theta$ collects the design variables and $\vct f_i$ are resampled from the force prior during optimization. For actuation-only design, every load is set to zero. Automatic differentiation provides the geometry gradients used by Adam\cite{Kingma2015}. Multiple targets can be incorporated by summing appropriately normalized losses.

Geometry optimization is followed by a search over manufacturable sensing layouts. The positioning of sensing electrodes is a categorical variable, and we optimize it by a random search, after optimizing the structure. We compile the list of all manufacturable electrode positions, select $m$ random configurations from the list and pick the one that performs best in terms of adaptation under the benchmark force distribution. In many cases of interest, this search can be conducted exhaustively. Notice that applying sensing electrodes on a predesigned geometry will also influence its mechanical and actuation properties. In our numerical analysis, however, we find that the small number and size of electrodes make this effect negligible.

\section*{Additional information}
Correspondence and requests for materials should be addressed to Marco Maurizi. 

\end{document}